\documentclass[journal,twoside,web]{ieeecolor}
\usepackage{tmi}
\usepackage{cite}
\usepackage{amsmath,amssymb,amsfonts}
\usepackage{algorithmic}
\usepackage{graphicx}
\usepackage{booktabs}
\usepackage{textcomp}
\usepackage{subfig}
\usepackage{placeins}
\usepackage{soul}
\usepackage{listings}
\usepackage{etoolbox}
\lstdefinestyle{custom}{
    basicstyle=\ttfamily\small, 
    backgroundcolor=\color{white}, 
    frame=single, 
    breaklines=true, 
    rulecolor=\color{black}, 
    commentstyle=\color{green},
    keywordstyle=\color{blue},
    stringstyle=\color{red},
    showstringspaces=false,
}

\usepackage[utf8]{inputenc} 
\usepackage[T1]{fontenc}    
\usepackage{url}            
\usepackage{nicefrac}       
\usepackage{microtype}      
\usepackage{xcolor}         
\usepackage{orcidlink}
\usepackage{multirow}
\usepackage{color}
\usepackage{xcolor}
\usepackage{colortbl}
\definecolor{mygray}{gray}{.9}
\usepackage{hyperref}
\usepackage{multicol}
\usepackage{makecell}
\usepackage{hyperref}
\usepackage[ruled]{algorithm2e}
\definecolor{revision}{RGB}{0, 0, 0}
\definecolor{revision2}{RGB}{0, 0, 0}
\definecolor{response}{RGB}{0, 0, 139}
\definecolor{letter}{RGB}{0, 60, 255}
\definecolor{summary}{RGB}{0, 60, 255}

\newcommand{\myparagraph}[1]{\noindent\textbf{#1}}
\newcommand{\granitemodel}{\texttt{granite-embedding-}\allowbreak\texttt{small-english-r2}}

\def\BibTeX{{\rm B\kern-.05em{\sc i\kern-.025em b}\kern-.08em
    T\kern-.1667em\lower.7ex\hbox{E}\kern-.125emX}}
\begin{document}
\title{Language-Guided Triplet Learning for Personalized Radiation Therapy}
\author{Zihan Li, Yuhan Wang, Han Liu, Simon Arberet, Martin Kraus, Paul E. Kinahan,~\IEEEmembership{Life Fellow,~IEEE}, Florin-Cristian Ghesu, Dorin Comaniciu,~\IEEEmembership{Fellow,~IEEE}, Ali Kamen, Riqiang Gao
\thanks{Zihan Li is with the Department of Bioengineering and Department of Radiology, University of Washington, Seattle, WA 98195, USA and Siemens Healthineers, Princeton, NJ 08540, USA.}
\thanks{Yuhan Wang is with the Department of Computer Science and Engineering, University of California, Santa Cruz, CA 95064, USA.}
\thanks{Han Liu, Simon Arberet, Dorin Comaniciu, Ali Kamen, and Riqiang Gao are with Siemens Healthineers, Princeton, NJ 08540, USA.}
\thanks{Martin Kraus and Florin-Cristian Ghesu are with Siemens Healthineers, Erlangen, 91052, Germany.}
\thanks{Paul E. Kinahan is with the Department of Bioengineering and Department of Radiology, University of Washington, Seattle, WA 98195, USA.}
\thanks{This work was done during Zihan Li's and Yuhan Wang's internship at Siemens Healthineers.}
\thanks{Contact: Riqiang Gao, riqiang.gao@siemens-healthineers.com.}
}

\maketitle
\begin{abstract}
Radiotherapy planning traditionally relies on site-specific models that lack flexibility and require extensive resources for each clinical context. We present Language-Guided Triplet Learning (LGT), a unified framework for multi-site radiotherapy dose prediction and recurrent estimation that integrates user preferences through natural language conditioning. \textcolor{revision}{Our framework comprises three interconnected components: a Language Guided Encoder built on MedNext architecture for multimodal feature extraction, a Text Conditioning Decoder incorporating planning text embeddings for 3D dose prediction, and a Response Estimation Head for recurrence prediction after treatment.} We introduce a novel training strategy combining symmetric triplet contrastive learning across imaging, dose, and text modalities, weighted reconstruction loss prioritizing high-dose regions, and variance consistency learning with Monte Carlo dropout for uncertainty quantification. To enable comprehensive evaluation, we curate RT-16K, a large-scale multimodal dataset comprising 16,000+ radiotherapy cases across seven cohorts and three cancer sites (head-and-neck, lung, prostate) with diverse treatment modalities. Integrated learning of dose prediction and recurrence estimation demonstrates predicting radiotherapy outcomes before treatment delivery. Extensive experiments demonstrate that LGT outperforms existing representative approaches while enabling flexible adaptation to varying preferences.
\end{abstract}


\section{Introduction}

\IEEEPARstart{M}{edical} Radiotherapy (RT) represents a cornerstone treatment modality in modern oncology, indicated for approximately half of cancer patients~\cite{huynh2020artificial}. The success of radiotherapy critically depends on precise dose delivery to eradicate tumor cells while sparing healthy tissue. RT planning is a complex, multidisciplinary process involving oncologists, physicists, and dosimetrists~\cite{elmore2019global,lou2019image}. The complexity arises from diverse factors including tumor location, cancer stage severity, and machine limitations, requiring iterative refinement to achieve optimal patient-specific solutions. Furthermore, planning preferences vary across institutions based on different clinical guidelines and practices. \textcolor{revision}{In modern treatment planning systems such as Varian Eclipse, one round adjustment for head-and-neck cancer can take 15-40 minutes depending on computing resources, extending complete RT planning process to several working hours~\cite{gao2025automating}.}
\begin{figure}[t]
\setlength{\abovecaptionskip}{1mm}
\centering
\includegraphics[width=0.95\linewidth]{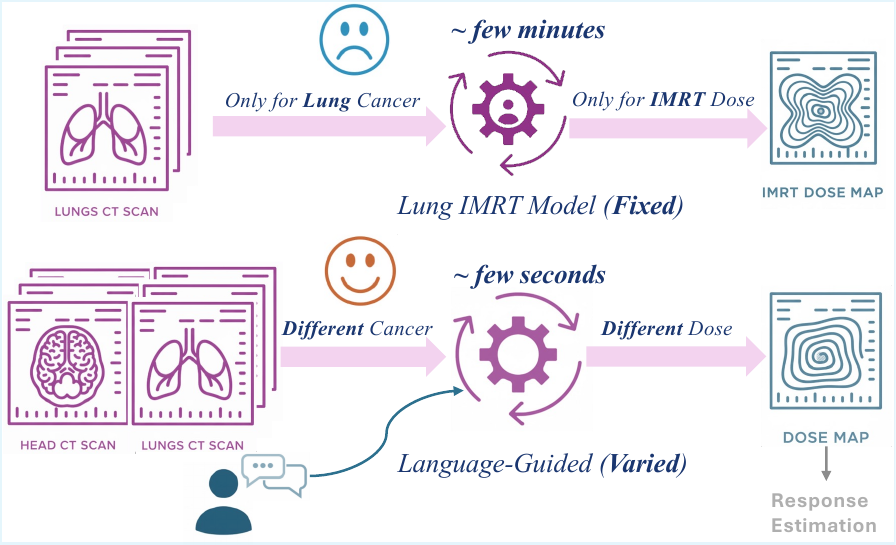}
\caption{The illustrative comparison between traditional one-model-per-context method (upper) and our proposed LGT framework (lower). The shown time is intended for intermediate configuration/objective selection with 3D dose.}
\label{LGT_intro}
\vspace{-7mm}
\end{figure}

Deep learning has been increasingly adopted across the RT planning workflow, spanning dose prediction~\cite{kui2024review,Babier2020OpenKBP:Challenge,gao2023flexible,zhang2024dosediff}, fluence map generation~\cite{Wang2020FluenceTherapy,arberet2025beam}, dose calculation~\cite{xing2020feasibility}, and end-to-end pipelines~\cite{gao2024multi,hrinivich2024clinical,li2026opera,li2026multimodal}. Dose prediction has garnered particular attention due to its potential to streamline planning by providing rapid estimates of achievable dose distributions. However, AI integration in radiotherapy remains limited by fundamental challenges. Most approaches follow a \textit{one-model-per-context} paradigm, developing separate models for specific anatomical sites, cancer types, and institutional practices (Figure~\ref{LGT_intro}). The OpenKBP challenge~\cite{Babier2020OpenKBP:Challenge} focused on fixed prescriptions and beam configurations for head-and-neck cancer. Recently, Gao et al.~\cite{gao2025automating} organized a multi-site GDP-HMM challenge encompassing head-and-neck and lung cancer with various techniques and prescriptions, advancing toward multi-context scenarios. However, top solutions hard-coded multi-modal conditions and fixed structure names, limiting scalability and flexibility. Moreover, no prior study has explored joint learning of dose prediction and outcome estimation, despite the natural connection between predicting dose distributions and estimating therapy response.
Herein, we present Language-Guided Triplet Learning (LGT), a novel framework addressing these challenges through several key innovations as follows:
\begin{itemize}
\item \textbf{Language-Guided Planning:} A shared dose-prediction framework is evaluated across three anatomical sites and two delivery modalities using controlled planning descriptions of treatment specifications, enabling flexible adaptation to user preferences, structure names,  and treatment specifications.
\item \textbf{Multimodal Triplet Contrastive Learning:} A symmetric triplet contrastive learning approach aligning imaging features, dose distributions, and textual treatment descriptions by increasing the mutual information between cross-modal representations in a shared embedding space, enabling effective cross-modal knowledge transfer.
\item \textbf{Joint Response Prediction:} Integrated learning of dose prediction and recurrence estimation, demonstrating that our model can effectively predict the radiotherapy response before treatment delivery, potentially supporting rapid optimization of both dosimetric predictions and clinical outcomes at the planning stage.
\end{itemize}
To our knowledge, we construct the largest multimodal radiotherapy dataset (RT-16K) to date comprising 16,000+ cases across seven cohorts from four sources, covering three cancer sites (head-and-neck, lung, prostate), multiple treatment techniques (IMRT, VMAT), and language specifications. Extensive experiments demonstrate that LGT outperforms the top challenge solutions in dose prediction while providing flexibility through natural language conditioning. With joint response prediction capability, our model demonstrates the value of dose prediction in improving treatment outcome estimation, advancing toward personalized, scalable radiotherapy planning.

\section{Related Work}
\label{sec:related_work}

\myparagraph{3D Dose Prediction.}
Traditional knowledge-based planning relied on statistical models and handcrafted features, e.g., RapidPlan of Varian \cite{varian2024rapidplan}, which provides limited generalizability beyond specific clinical scenarios. The deep learning revolution has enabled data-driven approaches that learn complex mappings from patient anatomy and treatment parameters \cite{barragan2019three,gao2023flexible,babier2021openkbp,gao2025automating,gronberg2023deep,feng2023diffdp,zhang2024dosediff,fu2023sp,fu2024md}. These models commonly utilize CT images, contours of planning target volume (PTV) and organs at risk (OARs) to predict the 3D dose distribution. Some studies have also incorporated additional inputs such as dose prescriptions, beam angles \cite{gao2023flexible,gao2025generative} and pretrained diffusion models \cite{wang2026any2any}. Currently, researchers primarily encode all conditions as fixed-dimensional representations, which hinders scalability and flexibility in personalized radiation therapy.

\myparagraph{Contrastive Learning.} Contrastive learning has emerged as a powerful paradigm for learning discriminative feature representations by maximizing agreement between augmented views of the same data while minimizing agreement between views of different data samples~\cite{gao2024sculpting,li2025visionunite,shan2025stpnet,wei2026synmamba}. Foundation models such as CLIP~\cite{radford2021learning}, SigLIP~\cite{zhai2023sigmoid,tschannen2025siglip}, and MetaCLIP~\cite{xu2023demystifying,chuang2025meta} have demonstrated the effectiveness of vision-language contrastive learning at scale, inspiring domain-specific adaptations like BiomedCLIP~\cite{zhang2023biomedclip} for medical imaging. Saporta et al.~\cite{saporta2024contrasting} proposed Symile for model-agnostic representation learning across unlimited modalities, while Li et al.~\cite{li2025learning} introduced triplet correspondence learning for composed image retrieval. However, these general-purpose approaches lack integration of clinical knowledge for treatment planning. In radiation therapy, contrastive learning has been primarily limited to single-modality scenarios~\cite{sheng2023multi}. Unlike prior methods designed for general vision tasks~\cite{li2025boosting,li2025scale,li2026large}, our LGT framework introduces planning-guided symmetric triplet contrastive learning that aligns imaging features, dose distributions, and treatment specifications through natural language conditioning.

\myparagraph{RT Response Prediction.} Predicting radiotherapy treatment response remains a critical challenge in personalized cancer care, encompassing both dose prediction and clinical outcome modeling. Traditional approaches to radiotherapy outcome prediction have relied on analytical models such as normal tissue complication probability (NTCP) and tumor control probability (TCP) models~\cite{langendijk2013selection,appelt2022deep}, which necessitate crude data reduction techniques like dose-volume histograms (DVHs) to represent complex three-dimensional treatment data~\cite{quik2016individual,duan2025response}. While these reduced-dimensionality methods enable straightforward statistical modeling, they inherently discard valuable spatial dose information that may be predictive of treatment outcomes~\cite{lou2019image}.
Deep learning has enabled more sophisticated approaches by directly utilizing full three-dimensional spatial dose distributions for outcome prediction~\cite{zhen2017deep,ibragimov2019neural,ibragimov2020deep}. However, a fundamental limitation persists: most outcome prediction models utilize the delivered (post-treatment) dose distribution, which is unavailable at the time of treatment planning when clinical decisions must be made~\cite{chen2026ka}. Our work addresses this gap by integrating language-guided contrastive learning with dose prediction, enabling the model to leverage textual information for enhanced dose distribution prediction at the treatment planning stage.

\setlength{\abovedisplayskip}{1pt}
\setlength{\belowdisplayskip}{1pt}
\setlength{\abovedisplayshortskip}{1pt}
\setlength{\belowdisplayskip}{1pt}
\begin{figure*}[!t] 
\setlength{\abovecaptionskip}{0.5mm}
  \centering
    \includegraphics[width=\textwidth]{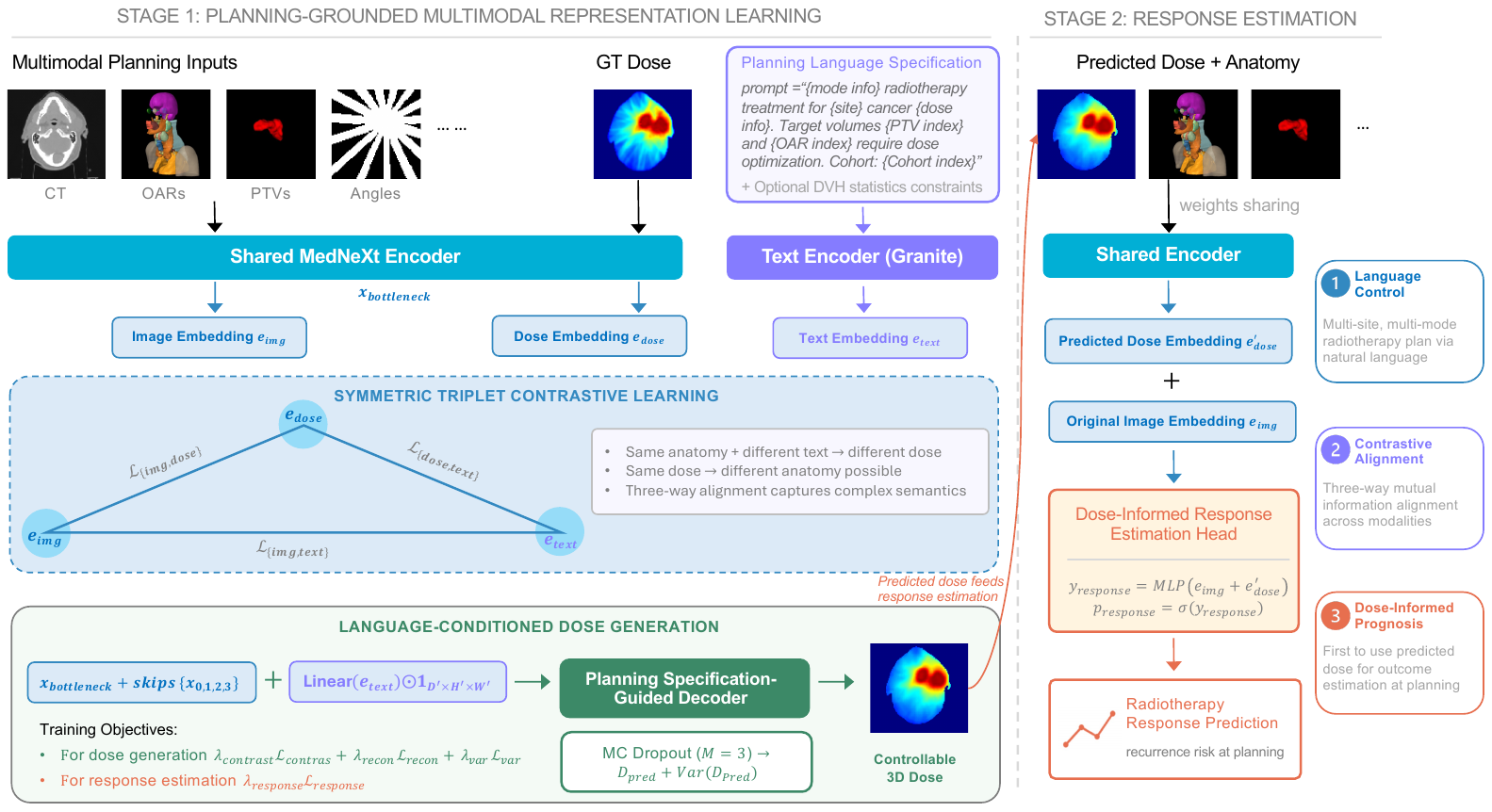}
    \caption{The Language Guided Triplet (LGT) framework consists of two stages. In Stage 1, a shared MedNeXt encoder and a text encoder (Granite Embedding R2 model) extract embeddings from imaging inputs (CT, OARs, PTVs, Angles settings), dose distributions, and  language specifications, which are aligned in a unified space via symmetric triplet contrastive learning. In Stage 2, the predicted dose and anatomical embeddings are fused through a Dose-Informed Response Estimation Head to predict treatment outcomes before therapy.}
  \label{LGT_method}
  \vspace{-6.5mm}
\end{figure*}

\section{Methodology}
\label{sec:method}

\subsection{Planning-Grounded Multimodal Learning}
The Language Guided Triplet Encoder serves as the feature extraction backbone, built upon the MedNext \cite{roy2023mednext} architecture as shown in Figure \ref{LGT_method}. It processes seven-channel input volumes comprising CT scans, OARs masks, PTVs masks, and configurations through five progressive downsampling stages. Each encoder stage $i$ consists of MedNext blocks with depthwise separable convolutions. Following the bottleneck stage, global average pooling and a feature projection network map representations to target embeddings:
\begin{equation}
e_{\text{image}} = \text{MLP}(\text{GAP}(x_{\text{bottleneck}}))
\end{equation}
where dropout regularization with rate 0.1 is applied between the linear transformations to mitigate overfitting. The encoder architecture enables intermediate feature extraction at each hierarchical level, facilitating skip connections for subsequent dose reconstruction. The forward pass returns both the final embedding $e_{\text{image}}$ and intermediate feature maps $\{x_{0}, x_{1}, x_{2}, x_{3}, x_{\text{bottleneck}}\}$ when required.\\
\myparagraph{Triplet Contrastive Learning.} In this work, \emph{triplet} denotes the three modalities: imaging, dose, and text. Operationally, their alignment is implemented by averaging the bidirectional pairwise InfoNCE losses for image--text, image--dose, and dose--text pairs. Under the usual InfoNCE sampling assumptions, each pairwise objective provides a lower bound on its corresponding pairwise mutual information. For a batch of $N$ samples, let $\{e_{i}^{\text{img}}\}_{i=1}^{N}$, $\{e_{i}^{\text{dose}}\}_{i=1}^{N}$, and $\{e_{i}^{\text{text}}\}_{i=1}^{N}$ denote $\ell_{2}$-normalized embeddings from the encoder and text projector. We compute pairwise cosine similarity matrices scaled by a learnable temperature parameter $\tau$:
\begin{equation}
S_{ij}^{\{\text{M}_{A}, \text{M}_{B}\}} = \frac{e_{i}^{\text{M}_{A}} \cdot e_{j}^{\text{M}_{B}}}{\tau},
\end{equation}
where $\text{M}_{A}$ and $\text{M}_{B}$ are the modalities sampled from $\{$img, dose, text$\}$. \textcolor{revision}{In this work, \emph{triplet} refers to the set of three modalities rather than a classical margin-based anchor-positive-negative triplet loss. Operationally, the objective performs symmetric tri-modal alignment by averaging the bidirectional InfoNCE losses for image--text, dose--text, and image--dose pairs.}
The contrastive loss treats each row and column of these similarity matrices as a classification task, where diagonal elements correspond to positive pairs. We apply cross-entropy loss bidirectionally for each modality pair:
\begin{equation}
\begin{split}
\small
\mathcal{L}_{\{\text{M}_{A}, \text{M}_{B}\}} = \frac{1}{2N}\bigg[\sum_{i=1}^{N} \text{CE}(S_{i,:}^{\{\text{M}_{A}, \text{M}_{B}\}}, i) \\
\small
+ \sum_{j=1}^{N} \text{CE}(S_{:,j}^{\{\text{M}_{A}, \text{M}_{B}\}}, j)\bigg],
\end{split}
\end{equation}
where $\text{CE}(\cdot, \cdot)$ denotes the cross-entropy function. The total contrastive loss averages across all three modality pairs:
\begin{equation}
\mathcal{L}_{\text{contrast}} = \frac{1}{3}(\mathcal{L}_{\{\text{img},\text{text}\}} + \mathcal{L}_{\{\text{dose},\text{text}\}} + \mathcal{L}_{\{\text{img},\text{dose}\}}).
\end{equation}

The contrastive loss approximates a lower bound on mutual information through the InfoNCE framework \cite{oord2018representation}:
\begin{equation}
I(E^{\text{M}_A}; E^{\text{M}_B}) \geq \log N - \mathcal{L}_{\{\text{M}_A, \text{M}_B\}}
\end{equation}

This relationship emerges from applying a variational lower bound to the mutual information using the critic function $f(e_A, e_B) = \exp(e_A \cdot e_B / \tau)$. The contrastive loss $\mathcal{L}_{\{\text{M}_A, \text{M}_B\}}$ effectively estimates the log ratio between the joint distribution $p(e_A, e_B)$ and the product of marginals $p(e_A)p(e_B)$ through negative sampling, where each positive pair $(e_i^A, e_i^B)$ is contrasted against $N-1$ negative samples. \textcolor{revision}{For each pair $(M_A,M_B)$, InfoNCE gives $I(E^{M_A};E^{M_B})\geq \log N-\mathcal{L}_{\{M_A,M_B\}}$.  When we sum this bound over all three modality pairs (image-text, image-dose, text-dose), we maximize a lower bound on the sum of pairwise mutual information between modalities, which is different from traditional three-way mutual information.}

\subsection{Language-Conditioned Dose Generation}
\textcolor{revision}{Language specifications are encoded with the pretrained Granite Embedding R2 model (\granitemodel{}) \cite{awasthy2025granite}. The Granite encoder remains frozen during all experiments. In Stage 2, the original seven-channel input produces $e_{img}$, and an otherwise identical input in which the CT channel is replaced by predicted dose produces $e'_{dose}$ through the same shared-weight MedNeXt encoder.} The Planning Specification-Guided (Text Conditioning) Decoder reconstructs three-dimensional dose distributions by integrating text-derived treatment guidance with hierarchical image features. This decoder architecture employs a U-Net-like structure with skip connections, enhanced by text-conditioned modulation at the bottleneck level. Text features derived from planning text embeddings ($e_{text} \in \mathbb{R}^{384}$) are first projected to match bottleneck channel dimension:
\begin{equation}
t_{\text{cond}} = \text{Dropout}\left(\text{ReLU}\left(\text{Linear}(e_{text})\right)\right)
\end{equation}

The text conditioning $t_{\text{cond}}$ is broadcasted and combined with bottleneck features through treatment specification injection:
\begin{equation}
z_{0} = x_{\text{bottleneck}} + t_{\text{cond}} \odot 1_{D' \times H' \times W'}
\end{equation}
where $1_{D' \times H' \times W'}$ represents spatial broadcasting to match the bottleneck spatial dimensions. The decoder progresses through five upsampling stages to generate decoded features $\{z_{0}, z_{1}, z_{2}, z_{3}, z_{4}\}$, symmetrically mirroring the encoder architecture. At each stage, the decoder uses a skip connection strategy to preserve fine-grained spatial information while enabling gradient flow during backpropagation. 

The final dose prediction is generated through a convolution module followed by the sigmoid activation to ensure the non-negative output values of predictions:
\begin{equation}
D_{\text{pred}} = s_{\text{out}} \cdot \sigma(\text{Conv}(z_{4}))
\end{equation}
where $\sigma(\cdot)$ denotes the sigmoid function and $s_{\text{out}}$ is a scaling factor (typically 8.0) to match the dose range in practice. When enabled, multiple forward passes are performed with dropout layers active:
\begin{equation}
D_{\text{pred}}^{(m)} = \text{Decoder}(x_{\text{bottleneck}}, \{x_{j}\}, t; \text{dropout} = \text{True})
\end{equation}
where $m \in \{1, 2, \ldots, M\}$ indexes the MC samples. The mean prediction $\bar{D}_{\text{pred}} = \frac{1}{M}\sum_{m=1}^{M} D_{\text{pred}}^{(m)}$ and variance $\text{Var}(D_{\text{pred}})$ provide point estimates and uncertainty quantification. MC dropout rate is $0.1$, with $M = 3$ used during training. With dropout active, repeated forward passes yield a mean dose prediction and a voxel-wise sample variance. We interpret this variance as an approximate relative indicator of epistemic uncertainty arising from the stochastic model predictions.\\
\myparagraph{Weighted Reconstruction Learning.}
The dose reconstruction objective supervises the text-guided decoder to generate accurate three-dimensional dose distributions. Rather than employing standard $\ell_{1}$ loss, we introduce a weighted reconstruction loss that prioritizes accuracy in high-dose regions. Let $D_{\text{pred}}$ and $D_{\text{gt}}$ denote the predicted and ground truth dose distributions, respectively. The weighted $\ell_{1}$ loss is formulated as:
\begin{equation}
\begin{split}
\mathcal{L}_{\text{recon}} = \frac{1}{|\Omega|}\sum_{v \in \Omega} |D_{\text{pred}}(v) - D_{\text{gt}}(v)| \\
+ \frac{1}{|\Omega|}\sum_{v \in \Omega} w(v)|D_{\text{pred}}(v) - D_{\text{gt}}(v)|,
\end{split}
\end{equation}
where $\Omega$ denotes the set of all voxels in the volume, and $w(v)$ represents the spatially varying weight with $\epsilon = 10^{-6}$:
\vspace{1mm}
\begin{equation}
w(v) = \frac{D_{\text{gt}}(v)}{\max_{u \in \Omega} D_{\text{gt}}(u) + \epsilon}.
\vspace{1mm}
\end{equation}

\textcolor{revision}{The unweighted $\ell_1$ term supervises all voxels, including low-dose OARs; the dose-weighted term provides additional emphasis rather than replacing global supervision. This weighting scheme assigns higher importance to voxels receiving substantial radiation dose, aligning the optimization with objective priorities. The first term encourages reasonable predictions across all regions and the second term emphasizes accuracy where dose delivery is most consequential.}

\begin{figure*}[!t] 
  \centering
    \includegraphics[width=\linewidth]{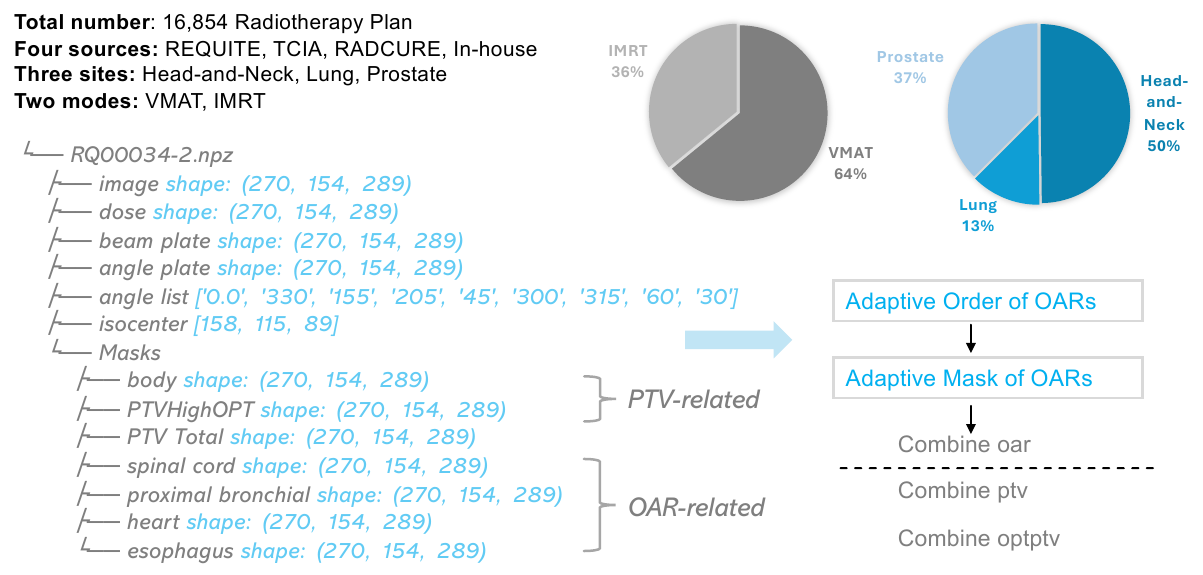}
    \vspace{-1mm}
    \caption{The Large-scale Multimodal Radiation Therapy Dataset (RT-16K) is the largest multimodal radiotherapy dataset to date, comprising 16$,$854 treatment plans aggregated from REQUITE, The Cancer Imaging Archive, RADCURE, and in-house institutional data, covering three anatomical sites (head-and-neck, lung, prostate) and two modes (VMAT, IMRT). Each plan includes CT images, 3D dose distributions, planning configuration parameters (beam plate, angle plate, angle list), isocenter coordinates, and anatomical structure masks, with all volumetric data standardized to a unified spatial dimension; an adaptive processing pipeline further accommodates variable numbers of organs at risk (OARs) across cases and sites.}
  \label{Appendix:Fig_6}
\end{figure*}

\subsection{Uncertainty-Aware Joint Prediction Framework}
The dose-informed response estimation head predicts binary recurrence status from complementary image and predicted-dose representations. Let $X_{\mathrm{img}}$ denote the original seven-channel input comprising CT, anatomical masks, and beam-related channels. Channel assembly at the volumetric input level is distinct from latent feature fusion. The shared MedNeXt encoder produces $e_{\mathrm{img}}=E_{\theta}(X_{\mathrm{img}})$. A second seven-channel input, $X_{\mathrm{pred}}$, retains the same non-CT channels and replaces the CT channel with the predicted dose; the same encoder produces $e'_{\mathrm{dose}}=E_{\theta}(X_{\mathrm{pred}})$. These embeddings are fused by elementwise addition, and the response head computes $y_{\mathrm{response}}=\mathrm{MLP}(e_{\mathrm{img}}+e'_{\mathrm{dose}})$ and $p_{\mathrm{response}}=\sigma(y_{\mathrm{response}})$. The text embedding is used for contrastive alignment and dose-decoder conditioning; it is not concatenated with image and dose embeddings at the response head. LGT$^{+}$ replaces the predicted dose in the second pathway with the corresponding  reference planned dose.\\
\myparagraph{Variance Consistency Learning.}
To enforce meaningful planning constraints on dose distributions, we introduce Monte Carlo dropout variance regularization. When Monte Carlo dropout is enabled during training ($M$ forward passes with active dropout), the decoder produces a distribution of predictions $\{D_{\text{pred}}^{(m)}\}_{m=1}^{M}$. We compute the variance across these stochastic samples:
\begin{equation}
V(v) = \text{Var}_{m=1}^{M}[D_{\text{pred}}^{(m)}(v)].
\end{equation}
For $M$ stochastic predictions, $\bar D(v)=M^{-1}\sum_mD^{(m)}(v)$ and $V(v)=(M-1)^{-1}\sum_m[D^{(m)}(v)-\bar D(v)]^2$. The regularizer $\mathcal L_{\mathrm{var}}=|\Omega|^{-1}\sum_{v\in\Omega}V(v)$ promotes consistency across dropout samples. At inference, $V(v)$ is used as a relative estimate of epistemic uncertainty.\\
\myparagraph{Radiotherapy Response Learning.}
Treatment outcome prediction leverages both planned anatomical configurations and anticipated dose distributions to estimate treatment outcome. The focal loss is used to supervise response prediction due to class imbalance, which down-weights well-classified examples and focuses on hard cases. For a predicted logit $z_i$ and ground truth label $y_i \in \{0, 1\}$ for sample $i$. $y_i = 0$ represents no recurrence and $y_i = 1$ represents recurrence, we compute binary cross-entropy firstly:
\begin{equation}
\text{BCE}_i = -[y_i \log(\sigma(z_i)) + (1 - y_i) \log(1 - \sigma(z_i))],
\end{equation}
where $\sigma(\cdot)$ denotes the sigmoid activation. The probability of correct classification is as follows:
\begin{equation}
p_{t,i} = \begin{cases} \sigma(z_i) & \text{if } y_i = 1 \\ 1 - \sigma(z_i) & \text{if } y_i = 0 \end{cases},
\end{equation}
which can be compactly expressed as $p_{t,i} = \exp(-\text{BCE}_i)$. The Focal Loss incorporates a focusing parameter $\gamma \geq 0$ that adjusts the down-weighting rate of easy examples, and a balancing factor $\alpha \in [0, 1]$ that addresses class imbalance:
\begin{equation}
\alpha_{t,i} = \begin{cases} \alpha & \text{if } y_i = 1 \text{ (recurrence)} \\ 1 - \alpha & \text{if } y_i = 0 \text{ (no recurrence)} \end{cases}.
\end{equation}
\textcolor{revision}{The complete Focal Loss formulation is:
\begin{equation}
\mathcal{L}_{\text{focal}}^{(i)} = \alpha_{t,i} (1 - p_{t,i})^\gamma \text{BCE}_i,
\end{equation}}where the modulating factor $(1 - p_{t,i})^\gamma$ approaches zero for well-classified examples ($p_{t,i} \to 1$), reducing their loss contribution. For misclassified examples with small $p_{t,i}$, the factor approaches 1. When increasing $\gamma$, it enhances focus on hard examples. Here we set $\alpha = 0.25$ and $\gamma = 2$ to reflect typical recurrence frequencies in clinical cohorts. The final response loss averages across the batch:
\begin{equation}
\mathcal{L}_{\text{response}} = \frac{1}{N}\sum_{i=1}^N \mathcal{L}_{\text{focal}}^{(i)},
\end{equation}

\subsection{Training Objective}
\textcolor{revision}{The complete training is sequential. Stage 1 minimizes $\lambda_{contrast}\mathcal{L}_{contrast}+\lambda_{recon}\mathcal{L}_{recon}+\lambda_{var}\mathcal{L}_{var}$ on RT-16K. Stage 2 initializes from Stage-1 weights and minimizes the complete objective after adding $\lambda_{response}\mathcal{L}_{response}$ on the downstream cohort. Response gradients update the response head and propagate through the predicted-dose/shared-encoder pathway. No gradient-surgery method is used; the retained dose objectives and validated loss weights regularize multi-task fine-tuning.} The complete training objective integrates all loss components through a weighted linear combination:
\begin{equation}
\begin{split}
\mathcal{L}_{\text{total}} = \lambda_{\text{contrast}}\mathcal{L}_{\text{contrast}} + \lambda_{\text{recon}}\mathcal{L}_{\text{recon}}\\
+ \lambda_{\text{var}}\mathcal{L}_{\text{var}} + \lambda_{\text{response}}\mathcal{L}_{\text{response}},
\end{split}
\end{equation}
where $\lambda_{\text{contrast}}$, $\lambda_{\text{recon}}$, $\lambda_{\text{var}}$, and $\lambda_{\text{response}}$ denote hyperparameters controlling the relative importance of each objective. 

In our experiments, we set $\lambda_{\text{contrast}} = 0.1$, $\lambda_{\text{recon}} = 1.0$, $\lambda_{\text{var}} = 0.1$, $\lambda_{\text{response}} = 1.0$ based on grid searching, balancing representation learning, accurate dose prediction and clinical outcome.

\section{Experiments}
\subsection{Implementation Details}
Our proposed LGT employs MedNext \cite{roy2023mednext} as the backbone.  
The AdamW optimizer is utilized with an initial learning rate of 1e-4, weight decay rate of 1e-4, and batch size of 8. \textcolor{revision}{In testing phase, we use MAE (Mean Absolute Error, within body mask and 5 Gy threshold following \cite{gao2025automating}), PSNR (Peak Signal-to-Noise Ratio), and sGPR (simplified Gamma Passing Rate) to compare the performance of 3D dose prediction. We simplify gamma calculation without including spatial component for efficiency \cite{hirashima2020improvement}.} Area Under the ROC Curve (AUC) and Accuracy (ACC)  are used in response prediction. Our LGT model (59M) inference with only 0.84 seconds (one case) of 9.39 GB on A100 GPU. Variance-consistency training uses $M=3$ stochastic passes. All main comparisons use single-pass inference for fair comparison. The uncertainty rejection analysis uses $M=3$ stochastic test-time passes. So uncertainty estimation has no effect on the runtime or predictions reported in the main comparisons. End-to-end training requires approximately 120 hours on four A100-40GB GPUs. Mixed precision training (FP16) is enabled via PyTorch's automatic mixed precision (AMP) to accelerate training. 

For all used baseline methods of the AAPM challenge \cite{AAPM_GDPHMM_2025}, we follow the training code and weights released by the organizers: \href{https://huggingface.co/Jungle15/GDP-HMM_baseline}{https://huggingface.co/Jungle15/GDP-HMM\_baseline}. The recurrence baselines are task-specific 3D adaptations of the baseline methods. Where an original model uses 2D images, its visual pathway is adapted to the common 3D MedNeXt-capacity setting. The comparative vision--language baselines use the same image/anatomy inputs, planning text, RT-16K patient partitions, and downstream recurrence head/training protocol. Initialization and method-specific objectives follow the respective original settings.

\begin{figure}[!t] 
  \centering
    \includegraphics[width=\columnwidth]{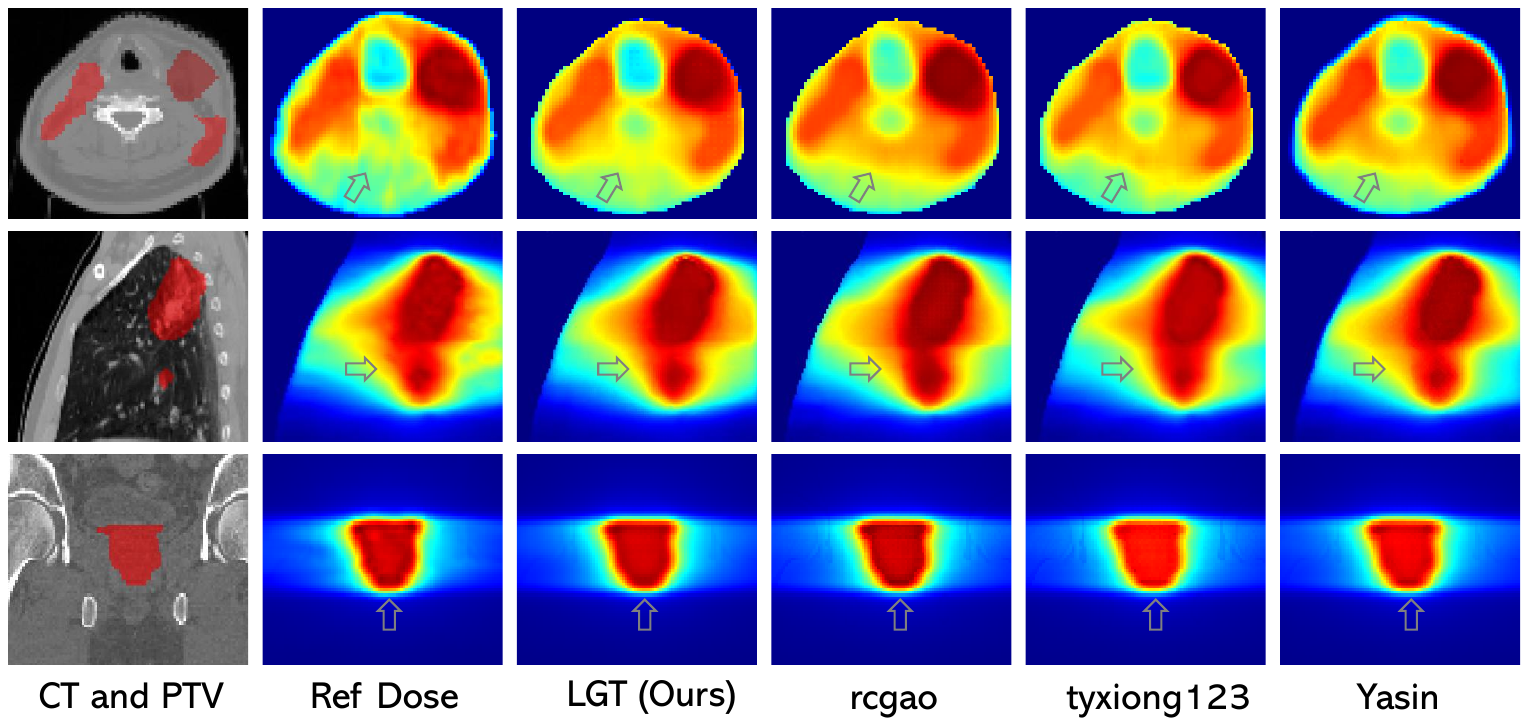}
    \caption{\textcolor{revision}{The comparison of qualitative results on three different sites: Head-and-Neck (Top), Lung (Middle), Prostate (Bottom).}}
  \label{results_Dose}
  \vspace{-2mm}
\end{figure}

\begin{table}[!t]
\LARGE
    \centering
    \caption{Comparisons of 3D Dose Prediction between LGT and others baseline methods on GDP-HMM. All of the methods are following GDP-HMM splits, where the test set is external cohort compare to train and validation sets.}
    \label{tab:Dose_GDP-HMM}
    \resizebox{\linewidth}{!}{
        \begin{tabular}{c|ccc}
        \hline
        \textbf{Method} & \textbf{MAE(Gy)} $\downarrow$ & \textbf{PSNR(dB)} $\uparrow$& \textbf{\textcolor{revision}{sGPR}(\%)} $\uparrow$\\\midrule
        BDCL \cite{teng2024beam} \textcolor{gray}{(MedIA 24)}& 2.254 & 30.67 & 77.0 \\
        Yasin \cite{AAPM_GDPHMM_2025} \textcolor{gray}{(AAPM 25'Chal.)}& \underline{2.071} & \underline{32.06} & 72.1 \\
        tyxiong123 \cite{AAPM_GDPHMM_2025} \textcolor{gray}{(AAPM 25'Chal.)}& 2.196 & 30.62 & 76.3\\
        rcgao \cite{AAPM_GDPHMM_2025} \textcolor{gray}{(AAPM 25'Chal.)}& 2.075 & 31.77 & 72.5 \\
        PVmed \cite{AAPM_GDPHMM_2025} \textcolor{gray}{(AAPM 25'Chal.)}& 2.169 & 31.53 & 71.0 \\
        SKLSDE-BH \cite{AAPM_GDPHMM_2025} \textcolor{gray}{(AAPM 25'Chal.)}& 2.256 & 31.34 & 71.5 \\
        MedVision \cite{AAPM_GDPHMM_2025} \textcolor{gray}{(AAPM 25'Chal.)}& 2.208 & 31.66 &  \underline{77.9} \\
        \midrule
        LGT (Ours)  & \textbf{1.741} & \textbf{32.13} & \textbf{85.1} \\ 
        \rowcolor{gray!20}
        \hline
        \end{tabular}
    }
\vspace{-5mm}
\end{table}

\myparagraph{Datasets.} The large-scale multimodal Radiation Therapy dataset (RT-16K) is constructed from seven datasets and four sources, including GDP-HMM \cite{gao2025automating}, REQUITE-Prostate \cite{seibold2019requite}, REQUITE-Lung \cite{seibold2019requite}, TCIA-HaN, and in-house cohort with head-and-neck. TCIA-HaN cohorts including RADCURE \cite{welch2023computed}, Head-Neck Cetuximab \cite{bosch2015head}, Head-Neck-PET-CT \cite{vallieres2017data}, HNC-IMRT-70-33 \cite{Buatti2024CT}, HNSCC \cite{grossberg2020hnscc}, and HNSCC-3DCT-RT \cite{bejarano2018head}. 
Both clinical plans and re-optimized plans with Eclipse Script API with varied configurations are included in this study. Each case includes CT scan, dose distribution, PTV/OAR contours, and configurations. Institutional head-and-neck cases (287 patients) processed as same as TCIA-HaN. RT-16K contains 16$,$854 cases across three sites (HaN: 8$,$393, Lung: 2$,$137, Prostate: 6$,$324) and two modes (VMAT: 10$,$802, IMRT: 6$,$052).

{Train, validation, and test splits are created at the patient level (not cohort-level for RT-16K); when a patient has multiple reference plans, including clinical and Eclipse-API re-optimized plans, all plans from that patient are assigned to the same split to prevent data leakage. Re-optimized plans are generated using the patient's CT, contours, prescription, and treatment configuration under specified planning preferences. They are used exclusively for Stage-1 dose-prediction and representation pretraining, with each plan's dose serving as its reference. They are excluded from downstream recurrence training and evaluation, and no recurrence labels are assigned to undelivered plans. Downstream recurrence modeling uses only clinical cases with observed recurrence labels. For LGT, the additional dose-derived representation is extracted from the predicted dose for the clinical planning input, whereas LGT$^{+}$ uses the corresponding clinical reference planned dose as input to the second encoder.}

\myparagraph{Adaptive Masking Strategy.} A key challenge in aggregating multi-institutional data is the variable number and nomenclature of OARs across different anatomical sites and clinical protocols. To address this heterogeneity within a unified framework, we develop an adaptive masking strategy that operates as follows: First, OARs are ordered by priorities based on expert guidelines. Second, individual binary masks are generated for each available OAR. Finally, these masks are dynamically combined to create unified PTV and OAR input channels, enabling the model to process heterogeneous multi-site data without requiring site-specific adaptations.

\subsection{3D Dose Prediction on Multi-site Datasets}
\subsubsection{Performance Comparison on GDP-HMM}
We first evaluate our proposed LGT framework on the GDP-HMM dataset, comparing against state-of-the-art methods including BDCL and top-performing six teams from the AAPM 2025 Challenge \cite{AAPM_GDPHMM_2025}. As shown in Table~\ref{tab:Dose_GDP-HMM}, LGT significantly outperforms all baseline methods across all metrics. Specifically, LGT achieves an MAE of 1.741 Gy, which represents a 15.9\% improvement over the best competing method (Yasin: 2.071 Gy). For PSNR, our method achieves 32.13 dB compared to 32.06 dB from the second-best approach. Most notably, LGT achieves a \textcolor{revision}{sGPR} of 85.1\%, substantially surpassing the best baseline (MedVision: 77.9\%).
The results validate incorporating natural language specifications through triplet contrastive learning enables more accurate dose predictions.
\begin{table}[!t]
\LARGE
    \centering
    \caption{Comparisons of 3D Dose Prediction between LGT and others baseline methods on REQUITE-Prostate dataset. All of the methods are trained on the RT-16k dataset.}
    \label{tab:Dose_REQUITE-Prostate}
    \resizebox{\linewidth}{!}{
        \begin{tabular}{c|ccc}
        \toprule
        \cellcolor{white} \textbf{Method} & \textbf{MAE(Gy)} $\downarrow$ & \textbf{PSNR(dB)} $\uparrow$ & \textbf{\textcolor{revision}{sGPR}(\%)} $\uparrow$\\\midrule
        BDCL \cite{teng2024beam} \textcolor{gray}{(MedIA 24)}&  1.844 & 34.44 & 68.2 \\
        Yasin \cite{AAPM_GDPHMM_2025} \textcolor{gray}{(AAPM 25'Chal.)}& 1.481 & 35.38 & \underline{80.0} \\
        tyxiong123 \cite{AAPM_GDPHMM_2025} \textcolor{gray}{(AAPM 25'Chal.)}& \underline{1.474} & 35.38 & 78.6 \\
        rcgao \cite{AAPM_GDPHMM_2025} \textcolor{gray}{(AAPM 25'Chal.)}& 1.476 & 35.41 & 80.0 \\
        PVmed \cite{AAPM_GDPHMM_2025} \textcolor{gray}{(AAPM 25'Chal.) }& 1.536 & 35.43  & 75.1 \\
        SKLSDE-BH \cite{AAPM_GDPHMM_2025} \textcolor{gray}{(AAPM 25'Chal.)}& 1.654 & 35.02 & 73.0 \\
        MedVision \cite{AAPM_GDPHMM_2025} \textcolor{gray}{(AAPM 25'Chal.)}& 1.503 & \underline{35.46} & 78.3 \\
        \midrule
        LGT (Ours)  & \textbf{1.319} & \textbf{35.81} & \textbf{83.4}\\
        \bottomrule
        \end{tabular}
    }
    \vspace{-4mm}
\end{table}

\subsubsection{Performance Comparison on REQUITE-Prostate}
To assess the generalization capability across different cancer sites and treatment modalities, we evaluate LGT on the REQUITE-Prostate dataset. As presented in Table~\ref{tab:Dose_REQUITE-Prostate}, our method consistently demonstrates superior performance when all models are trained on the RT-16k dataset. LGT achieves an MAE of 1.319 Gy, representing a 10.5\% improvement over the best baseline (tyxiong123: 1.474 Gy). For the \textcolor{revision}{sGPR} metric, LGT also outperforms all competing approaches. The consistent improvements across the GDP-HMM and REQUITE-Prostate datasets, which represent different anatomical sites (head-and-neck, lung, prostate) and treatment protocols, demonstrate the robustness of LGT. Unlike site-specific models, LGT handles multiple sites through a unified architecture by encoding treatment specifications via language.

Figure~\ref{results_Dose} provides qualitative comparisons across three different cancer sites: head-and-neck, lung, and prostate. The visualization clearly shows that LGT produces dose distributions that more closely match the reference dose compared to other methods. Our predicted dose maps exhibit sharper boundaries between high-dose and low-dose regions and better conformity to the target volume.
   
\subsection{Radiotherapy Response Prediction}
To evaluate the potential clinical utility of our framework for treatment outcome estimation, we conduct recurrence risk prediction experiments on both REQUITE-Prostate and REQUITE-Lung datasets. \textcolor{revision}{All contrastive baselines use the same 3D image/anatomy inputs, planning text, MedNeXt capacity, RT-16K patient splits, and downstream head/training protocol. LGT-Image (CT+anatomy), LGT$^{-}$ (tri-modal pretraining without predicted-dose input), LGT (predicted-dose input), and LGT$^{+}$ (reference-dose input) decompose gains from anatomical information, tri-modal alignment, and dose guidance.} \textcolor{revision}{The downstream task is binary recurrence-risk estimation: $y=1$ denotes a recorded recurrence and $y=0$ denotes no recorded recurrence at the last available cohort follow-up.} The comparison evaluates the complete framework, which combines tri-modal representation learning, supervised dose reconstruction, variance consistency, and a predicted-dose recurrence pathway. The contrastive baselines are trained with their own learning strategies with image/anatomy and text; their inferences have the same input as LGT. The LGT-Image, LGT$^{-}$, LGT, and LGT$^{+}$ comparisons provide complementary evidence about the contribution of image/anatomy features, dose-informed pretraining, and dose inputs.

As shown in Table~\ref{tab:Response_REQUITE-Prostate}, LGT  outperforms all baseline contrastive learning methods on the prostate cancer cohort. Our method achieves an AUC of 0.870, representing a 12.6\% improvement over the best competing approach (SigLIP2: 0.773). Notably, the ablation variant LGT$^{-}$ (without predicted dose as input) achieves an AUC of 0.805, still outperforming most baselines. LGT$^{+}$ (with ground truth dose as input) show comparable performance as LGT. \textcolor{revision}{We also conduct the paired significance tests on RQ-Prostate, which shows LGT significantly outperforms CLIP in AUC (0.870 [95\% CI, 0.784--0.957] vs. 0.565 [0.392--0.738]); the paired difference was 0.305 (95\% CI, 0.096--0.514; paired DeLong $P=0.004$). Accuracy was 0.903 (95\% CI, 0.830--0.946) vs. 0.786 (0.698--0.855), with all 12 discordant cases favoring LGT (two-sided exact McNemar $P<0.001$). Individual AUC and accuracy intervals were estimated with DeLong and Wilson methods, respectively.} Similar findings are drawn from REQUITE-Lung dataset (Table~\ref{tab:Response_REQUITE-Lung}).  The significant improvement of LGT over baselines validates our contribution: the joint learning of dose prediction and response estimation enables the model to leverage both anatomical features and anticipated dose distributions for more accurate prognostic predictions. 

\begin{table}[!t]
\LARGE
    \centering
    \caption{Performance Comparisons of Recurrence Risk Prediction on REQUITE-Prostate (RQ-Prostate) dataset. LGT-Image denotes model variant that excludes triplet learning and relies only on CT and anatomy. LGT$^{-}$ means the model variant without using the predicted dose as input. LGT$^{+}$ means the model variant using clinical planned reference dose as input.}
    \vspace{0mm}
    \label{tab:Response_REQUITE-Prostate}
    \resizebox{\linewidth}{!}{
        \begin{tabular}{c|cc|cc}
        \toprule
        \textbf{Method} & \textbf{Pretrain} & \textbf{Downstream} & \textbf{AUC} $\uparrow$& \textbf{ACC} $\uparrow$\\\midrule
        CLIP \cite{radford2021learning} \textcolor{gray}{(ICML 21)}& RT-16k & RQ-Prostate & 0.565 & 0.786 \\
        SigLIP \cite{zhai2023sigmoid} \textcolor{gray}{(ICCV 23)}& RT-16k & RQ-Prostate & 0.541 & 0.796 \\
        MetaCLIP \cite{xu2023demystifying} \textcolor{gray}{(ICLR 24)}& RT-16k & RQ-Prostate & 0.595 & 0.816 \\
        SigLIP2 \cite{tschannen2025siglip} \textcolor{gray}{(Arxiv 25)}& RT-16k & RQ-Prostate & \underline{0.773} & \underline{0.854} \\
        MetaCLIP2 \cite{chuang2025meta} \textcolor{gray}{(NIPS 25)}& RT-16k & RQ-Prostate & 0.642 & 0.854 \\
        BiomedCLIP \cite{zhang2023biomedclip} \textcolor{gray}{(NEJM AI 25)}& RT-16k & RQ-Prostate & 0.619 & 0.854 \\
        MDLM \cite{tian2025multimodal}  \textcolor{gray}{(npj DM 25)}& RT-16k & RQ-Prostate & 0.542 & 0.835 \\
        \midrule
        LGT (Ours) & RT-16k & RQ-Prostate & \textbf{0.870} & \textbf{0.903} \\\rowcolor{gray!20}
        \textcolor{revision}{LGT-Image (Ours)} & \textcolor{revision}{RT-16k} & \textcolor{revision}{RQ-Prostate} & \textcolor{revision}{0.702} & \textcolor{revision}{0.845} \\
        \rowcolor{gray!20}
        LGT$^{-}$ (Ours) & RT-16k & RQ-Prostate & 0.805 & 0.854 \\
        \rowcolor{gray!20}
        LGT$^{+}$ (Ours) & RT-16k & RQ-Prostate & 0.883 & 0.903 \\
        \bottomrule
        \end{tabular}
    }
\end{table}

\begin{table}[!t]
\LARGE
    \centering
    \caption{Performance Comparisons of Recurrence Risk Prediction on the REQUITE-Lung (RQ-Lung) dataset. LGT-Image denotes the model variant that excludes triplet learning and relies only on CT and anatomy. LGT$^{-}$ means the model variant without using predicted dose as input. LGT$^{+}$ means the model variant using clinical planned reference dose as input.}
    \vspace{0mm}
    \label{tab:Response_REQUITE-Lung}
    \resizebox{\linewidth}{!}{
        \begin{tabular}{c|cc|cc}
        \toprule
        \textbf{Method} & \textbf{Pretrain} & \textbf{Downstream} & \textbf{AUC} $\uparrow$& \textbf{ACC} $\uparrow$\\\midrule
        CLIP \cite{radford2021learning} \textcolor{gray}{(ICML 21)}& RT-16k & RQ-Lung & 0.655 & 0.561 \\
        SigLIP \cite{zhai2023sigmoid} \textcolor{gray}{(ICCV 23)}& RT-16k & RQ-Lung & 0.622 & 0.500 \\
        MetaCLIP \cite{xu2023demystifying} \textcolor{gray}{(ICLR 24)}& RT-16k & RQ-Lung & 0.633 & 0.606 \\
        SigLIP2 \cite{tschannen2025siglip} \textcolor{gray}{(Arxiv 25)}& RT-16k & RQ-Lung & 0.667 & 0.591 \\
        MetaCLIP2 \cite{chuang2025meta} \textcolor{gray}{(NIPS 25)}& RT-16k & RQ-Lung & \underline{0.701} & \underline{0.591}\\
        BiomedCLIP \cite{zhang2023biomedclip} \textcolor{gray}{(NEJM AI 25)}& RT-16k & RQ-Lung & 0.684 & 0.576 \\
        MDLM \cite{tian2025multimodal}  \textcolor{gray}{(npj DM 25)}& RT-16k & RQ-Lung & 0.584 & 0.515 \\
        \midrule
        LGT (Ours) & RT-16k & RQ-Lung & \textbf{0.731} & \textbf{0.682} \\\rowcolor{gray!20}
        \textcolor{revision}{LGT-Image (Ours)} & \textcolor{revision}{RT-16k} & \textcolor{revision}{RQ-Lung} & \textcolor{revision}{0.692} & \textcolor{revision}{0.606} \\\rowcolor{gray!20}
        LGT$^{-}$ (Ours) & RT-16k & RQ-Lung & 0.714 & 0.621 \\
        \rowcolor{gray!20}
        LGT$^{+}$ (Ours) & RT-16k & RQ-Lung & 0.725 & 0.652 \\
        \bottomrule
        \end{tabular}
    }
    \vspace{-3mm}
\end{table}

\subsection{Ablation Studies}
\subsubsection{Ablation Study of Proposed Components}
To assess the contribution of our key architectural components, we conduct ablation experiments on the GDP-HMM dataset (Table~\ref{tab:ablation_components}). We compare four configurations: (1) Dual Encoder (Image+Text) with MedNext Decoder, (2) Proposed Triplet Encoder with MedNext Decoder, (3) Dual Encoder (Image+Text) with Text Conditioning Decoder, and (4) our complete framework with Triplet Encoder and Text Conditioning Decoder. The results reveal that both proposed components contribute significantly to performance. Replacing the Dual Encoder with our Triplet Encoder improves MAE from 2.025 Gy to 1.832 Gy and \textcolor{revision}{sGPR} from 78.6\% to 83.7\%, demonstrating the effectiveness of aligning imaging, dose, and text features in a shared embedding space. Similarly, replacing the MedNext Decoder with our Text Conditioning Decoder improves MAE to 1.950 Gy and \textcolor{revision}{sGPR} to 80.5\%, validating the benefit of explicitly conditioning dose reconstruction on treatment specifications.

\begin{figure*}[!t] 
  \centering
    \includegraphics[width=\textwidth]{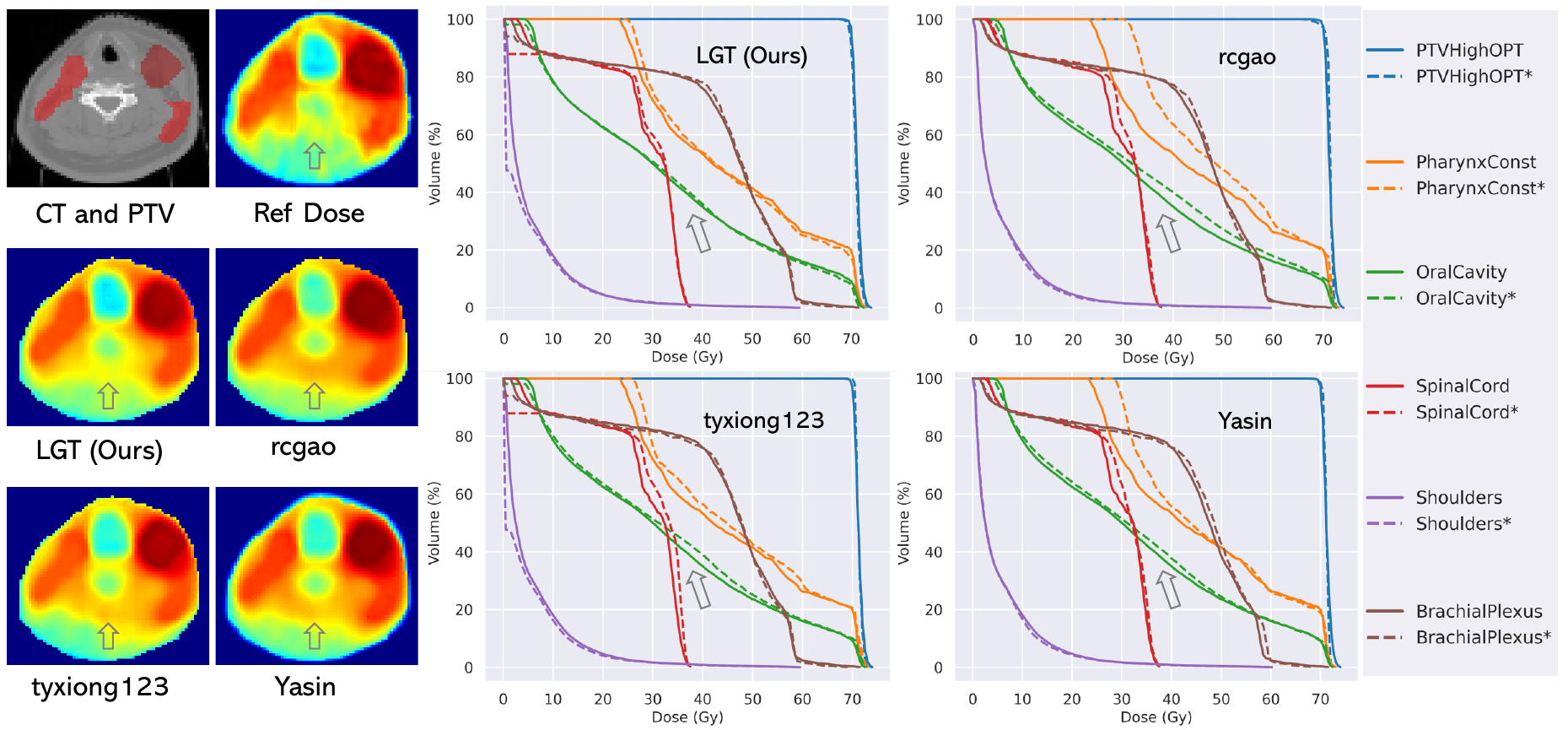}
    \vspace{-4mm}
    \caption{\textcolor{revision}{The joint analysis of DVH (Dose-Volume Histogram) and dose prediction on proposed LGT and other baseline methods. The solid lines are for Reference (Ref) Dose in DVH maps and the dash lines are for dose predictions of different methods.}}
  \label{results_DVH}
  \vspace{-4mm}
\end{figure*}

\subsubsection{Ablation Study of Text Injection}
Our language-guided approach simply provides a more flexible and interpretable way to encode the clinical information. We also provide comprehensive ablations in Table~\ref{tab:R1}. When text conditioning is completely removed (LGT without text), the results confirm that planning context is indeed valuable for dose prediction. Regarding the text injection strategy, we evaluated four alternatives. While multi-scale and cross-attention achieve comparable or slightly better performance, they require substantially higher computational cost due to additional conditioning operations at multiple decoder stages. FiLM-like \cite{perez2018film} modulation underperforms our approach. \textcolor{revision}{The 59M-parameter additive LGT requires 0.84 s and 9.39 GB per case on one A100, compared with 1.47 s and 11.68 GB for multi-scale conditioning.} Our additive broadcasting provides an optimal balance between performance and efficiency, justifying our design choice for potential clinical deployment. \textcolor{revision}{For a condition-matched comparison, LGT (numerical embedding) encodes the same site, modality, prescription, cohort, and optional DVH attributes as a structured vector, which are the same available conditioning attributes. Local categorical indices are used for cohort-specific PTV/OAR identifiers. Numerical conditioning improves over removing text, but language conditioning provides lower MAE and higher PSNR and sGPR, supporting the value of a shared semantic representation in addition to the conditioning attributes.}
\begin{table}[!t]
    \centering
    \LARGE
    \caption{\textcolor{revision}{Ablations of text injection on GDP-HMM.}}
    \resizebox{\linewidth}{!}{
    \begin{tabular}{c|ccc}
    \hline
       \textbf{Method} & \textbf{MAE(Gy)} $\downarrow$ & \textbf{PSNR(dB)} $\uparrow$& \textbf{\textcolor{revision}{sGPR}(\%)} $\uparrow$\\
         \hline
      Multi-scale & \textbf{1.719} & \textbf{32.29} & 85.4\\
      FiLM-like & 1.762 & 32.11 & 84.6\\
      Cross-attention & 1.746 & 31.95 & \textbf{85.6}\\
      Addition (default)& 1.741 & 32.13 & 85.1 \\\rowcolor{gray!20}
      \textcolor{revision}{LGT (numerical embedding)} & \textcolor{revision}{1.920} & \textcolor{revision}{31.32} & \textcolor{revision}{80.9} \\\rowcolor{gray!20}
      LGT (without text) & 2.009 & 31.18 & 79.4 \\
      \hline
    \end{tabular}}
    \label{tab:R1}
    \vspace{-2mm}
\end{table}

\subsubsection{Ablation Study of Encoder Backbone}
We conduct the ablation study of encoder backbone (Table~\ref{tab:R2}). MedNeXt achieves the best performance. Its advantages stem from transformer-driven scaling of convolutional networks that balances local feature extraction with global context modeling, while the hierarchical design facilitates skip connections essential for our text-conditioned decoder.

\begin{table}[!t]
    \centering
    \small
    \caption{Ablations of encoder backbone on GDP-HMM.}
    \begin{tabular}{c|ccc}
    \hline
       \textbf{Method} & \textbf{MAE(Gy)} $\downarrow$ & \textbf{PSNR(dB)} $\uparrow$& \textbf{\textcolor{revision}{sGPR}(\%)} $\uparrow$\\
         \hline
      MedNeXt & \textbf{1.741} & \textbf{32.13} & \textbf{85.1} \\
      UNet-3D & 1.833 & 31.75 & 83.7\\
      ViT-3D & 2.010 & 31.21 & 79.4\\ 
      \hline
    \end{tabular}
    \label{tab:R2}
    \vspace{-2mm}
\end{table}

\subsubsection{Ablation Study of Training Objectives}
\begin{table}[!t]
\LARGE
  \centering
  \caption{Ablations of Components on GDP-HMM.}
  \vspace{-1mm}
  \resizebox{\columnwidth}{!}{%
    \begin{tabular}{cc|cc|ccc}
    \toprule
    Dual En  & Triplet En & Med De & TC De   & \textbf{MAE(Gy)} $\downarrow$ & \textbf{PSNR(dB)} $\uparrow$& \textbf{\textcolor{revision}{sGPR}(\%)} $\uparrow$  \\
          \midrule
    \checkmark     &       &   \checkmark  &  & 2.025 & 31.26 & 78.6 \\
     & \checkmark     &   \checkmark   &  & 1.832 & 31.75 & 83.7 \\
   \checkmark     &       &   &  \checkmark & 1.950 & 31.55 & 80.5 \\
    & \checkmark     &  & \checkmark   & \textbf{1.741} & \textbf{32.13} & \textbf{85.1} \\
    \bottomrule
    \end{tabular}%
    }  
\label{tab:ablation_components}%
\vspace{-2mm}
\end{table}%

\begin{table}[!t]
\LARGE
  \centering
  \caption{Ablations of Training Objectives on GDP-HMM.}
  \vspace{-1mm}
  \resizebox{\columnwidth}{!}{%
    \begin{tabular}{cccc|ccc}
    \toprule
    L1 Loss & $L_{contrast}$ & $L_{recon}$ & $L_{var}$   & \textbf{MAE(Gy)} $\downarrow$ & \textbf{PSNR(dB)} $\uparrow$& \textbf{\textcolor{revision}{sGPR}(\%)} $\uparrow$  \\
          \midrule
    \checkmark  &   &   &  &  2.098 & 30.92 & 78.4 \\
    \checkmark &   \checkmark     &      &    &  1.887 & 31.59 & 82.1 \\
    \checkmark &    &   \checkmark   &   & 2.009 & 31.21 & 79.4 \\
    \checkmark & \checkmark     &  \checkmark   &  & 1.796 & 31.88 & 83.8 \\
    \checkmark & \checkmark     & \checkmark     & \checkmark  & \textbf{1.741} & \textbf{32.13} & \textbf{85.1}\\
    \bottomrule
    \end{tabular}%
    }  
\label{tab:ablation_loss}%
\vspace{-2mm}
\end{table}%
Table~\ref{tab:ablation_loss} presents the contribution of different loss components. Using only standard L1 loss yields suboptimal results. Adding contrastive loss $\mathcal{L}_{\text{contrast}}$ substantially improves performance, demonstrating the value of aligning multimodal representations. The weighted reconstruction loss $\mathcal{L}_{\text{recon}}$ also improves over baseline, though less than triplet contrastive learning. Combining both contrastive and weighted reconstruction losses yields 1.796 Gy MAE and 83.8\% \textcolor{revision}{sGPR}, showing complementary effects. Adding the variance consistency loss $\mathcal{L}_{\text{var}}$ further improves performance. This final configuration balances representation learning, accurate dose reconstruction, and uncertainty quantification, validating our multi-task training strategy. The progressive improvements demonstrate that each loss component addresses a distinct aspect of the learning objective, and their combination enables comprehensive optimization for language-guided radiotherapy.

\begin{figure*}[!t] 
  \centering
    \includegraphics[width=\textwidth]{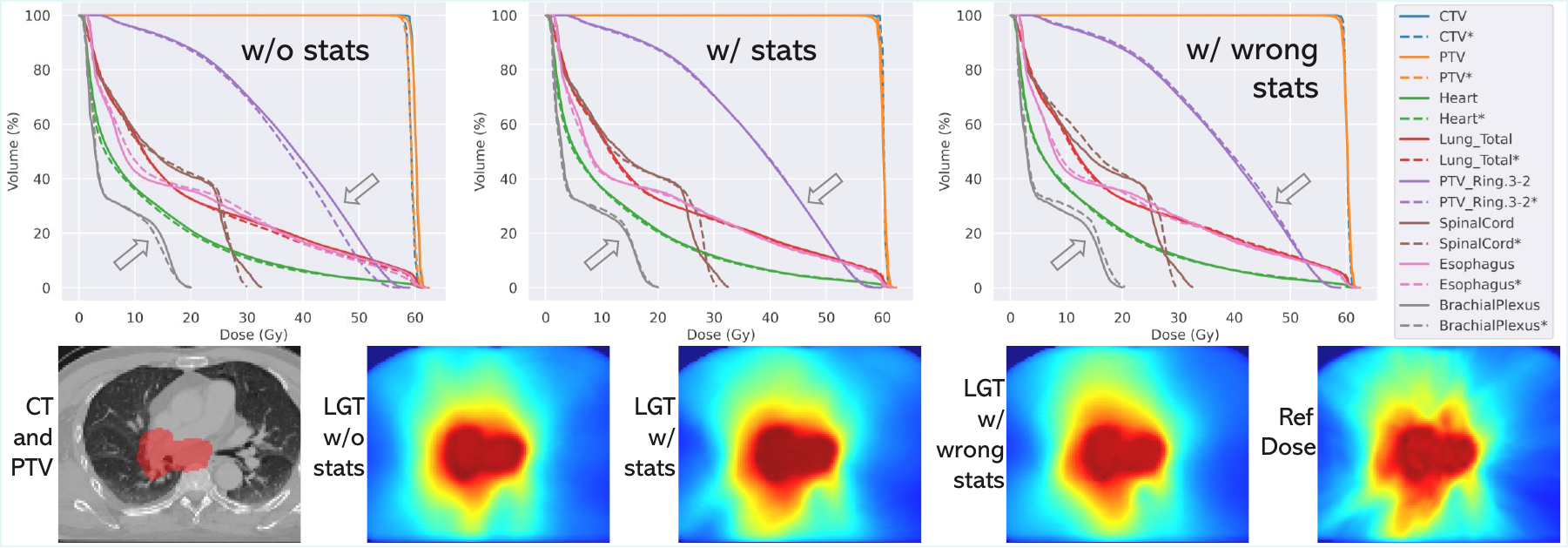}
    \vspace{-4mm}
    \caption{Qualitative dose and DVH comparison under statistical conditioning for one lung case. Conditions omit statistics, use statistics derived from the test reference dose, or use values perturbed by 10\%. Solid curves denote the original reference dose; dashed curves denote predictions. Differences illustrate reference reconstruction and conditioning sensitivity.}
  \label{results_Ablation}
  \vspace{-4mm}
\end{figure*}

\begin{table}[!t]
\footnotesize
  \centering
  \caption{Ablation of statistical conditioning for 3D dose prediction on GDP-HMM. The statistical-conditioning model is trained with statistical specifications. This ablation uses RT-16K training split. Perturbed statistics differ from reference values by 10\%. All metrics compare predictions with the same original reference.}
  \vspace{-1mm}
  \resizebox{\columnwidth}{!}{
    \begin{tabular}{c|ccc}
    \toprule
    \textbf{Method}   & \textbf{MAE(Gy)} $\downarrow$ & \textbf{PSNR(dB)} $\uparrow$& \textbf{\textcolor{revision}{sGPR}(\%)} $\uparrow$  \\
          \midrule
    LGT  w/o stats  & 1.701 & 32.44 & 86.1  \\
    LGT  w/ stats  & \textbf{1.609} & \textbf{32.46} & \textbf{88.1} \\
    LGT  w/ wrong stats & 1.816 & 31.89 & 83.8  \\
    \bottomrule
    \end{tabular}}
\label{tab:ablation_text}%
\vspace{-4mm}
\end{table}

\subsubsection{Ablation Study of Statistical Conditioning.}
To evaluate the flexibility of our language-guided framework for personalized treatment planning, we conduct experiments with different statistical specifications (Table~\ref{tab:ablation_text}) including Conformity Index/Homogeneity Index of PTV and Max/Mean Dose of different OARs. 
 
When provided with correct statistical preferences (conformity index, homogeneity index, and OAR dose constraints), performance improves and demonstrates a 5.4\% reduction in MAE and 2.0 \% improvement in \textcolor{revision}{sGPR}. Critically, when intentionally provided with incorrect statistics (10\% bias from correct values), performance degrades to 1.816 Gy MAE and 83.8\% \textcolor{revision}{sGPR}. This behavior validates two important properties of our framework: (1) the model effectively interprets and incorporates textual treatment specifications to generate personalized dose distributions, and (2) the predictions are appropriately sensitive to the specified constraints rather than simply ignoring the language input. The deterioration against the unchanged original reference after perturbation demonstrates sensitivity to the numerical conditioning. Demonstrating controllable personalization would require independently specified planning targets, direct comparison of achieved and requested DVH endpoints, evaluation of competing coverage/OAR objectives, and verification through a deliverable planning workflow. These assessments are outside the present experiment.

\begin{table}[!t]
\LARGE
  \centering
    \caption{Ablation Results of CT Input Size (image size) for 3D Dose and Response Prediction on REQUITE-Prostate.}
     \vspace{-1mm}
  \resizebox{\columnwidth}{!}{
    \begin{tabular}{c|ccccc}
    \toprule
    \multirow{2}[0]{*}{\textbf{Method}} & \multicolumn{3}{c}{\textbf{3D Dose Prediction}}  & \multicolumn{2}{r}{\textbf{Response Prediction}}\\
    \cmidrule(r){2-4} \cmidrule(r){5-6} 
    & {MAE(Gy)} $\downarrow$ & {PSNR(dB)} $\uparrow$& {\textcolor{revision}{sGPR}(\%)} $\uparrow$  & \multicolumn{1}{r}{AUC} $\uparrow$& {ACC} $\uparrow$\\
    \midrule
    LGT w/ Small-Size & 1.356 & 35.68 & 82.7 & 0.839 & 0.864 \\
    LGT w/ Medium-Size & \textbf{1.319} & 35.81 & 83.4 & 0.870 & 0.903 \\
    LGT w/ Large-Size & 1.334  & \textbf{35.86} & \textbf{83.8} & \textbf{0.883} & \textbf{0.903}\\
    \bottomrule
    \end{tabular}}
    \label{tab:ablation_CT}%
    \vspace{-4mm}
\end{table}

\subsubsection{Ablation Study of CT Scan Input Size}

We investigate the impact of CT scan input size on both dose prediction and response estimation tasks (Table~\ref{tab:ablation_CT}). Three image size configurations are evaluated: Small-Size (80×128×160), Medium-Size (96×128×160), and Large-Size (128×128×160). For 3D dose prediction, increasing image size from Small-Size to Medium-Size improves MAE from 1.356 Gy to 1.319 Gy, while further increasing to Large-Size yields 1.334 Gy MAE. Large-Size achieves 0.883 AUC compared to 0.839 AUC for Small-Size, representing a 5.2\% improvement. These results indicate that while our framework achieves strong performance even with lower-size inputs, higher-size CT scans enable more accurate dose prediction and more reliable outcome estimation.

\subsection{Explainability Analysis}
\subsubsection{Joint Analysis of DVH and Dose Prediction}
To provide planning interpretability of our dose predictions, we present a joint analysis combining dose-volume histograms (DVH) with spatial dose distributions in Figure~\ref{results_DVH}. The DVH curves visualize the percentage of volume receiving different dose levels per structure, which is widely used for evaluating treatment plan quality. For a representative head-and-neck case, our LGT demonstrates superior alignment with the reference DVH curves across anatomical structures. The predicted DVHs for critical organs at risk closely match the reference (solid lines), particularly for dose-limiting structures such as the spinal cord, where LGT maintains the characteristic sharp drop-off below 45 Gy. In contrast, baseline methods show noticeable deviations. For instance, the spinal cord DVH curves from competing methods exhibit premature drops or excessive high-dose volumes, indicating potential under-protection of this critical structure. For target coverage, the PTV curves from LGT prediction closely match the reference curves, maintaining the desired steep dose gradient that encourages adequate tumor coverage while minimizing dose to surrounding tissues. The spatial dose maps corroborate these DVH findings. LGT produces dose distributions with sharper delineation between high-dose target regions and low-dose normal tissues, evidenced by the distinct color transitions in the heatmaps.
\begin{table}[!t]
    \centering
    \small
    \caption{Justification of uncertainty validity on GDP-HMM.}
    \vspace{-1mm}
    \begin{tabular}{c|ccc}
    \hline
       \textbf{Rejection rate} & \textbf{MAE(Gy)} $\downarrow$ & \textbf{PSNR(dB)} $\uparrow$& \textbf{\textcolor{revision}{sGPR}(\%)} $\uparrow$\\
         \hline
      0\% & 1.741 & 32.13 & 85.1 \\
      10\% & 1.677 & 32.46 & 85.5 \\
      20\% & \textbf{1.566} & \textbf{33.07} & \textbf{86.0} \\
      \hline
    \end{tabular}
    \label{tab:R3}
    \vspace{-4mm}
\end{table}
\subsubsection{Personalized Language Guided Dose Analysis}
\textcolor{revision}{Optional DVH guidance is appended to the controlled prompt as explicit structure-value pairs. It includes PTV conformity and homogeneity indices and OAR mean/maximum dose constraints, with dose values reported in Gy. Statistical specifications are present during training for the corresponding model; at evaluation, correct values are compared with omitted values and values perturbed by 10\%.} Figure~\ref{results_Ablation} demonstrates the controllability and interpretability of our language-guided framework through a lung cancer case with three experimental conditions: without statistical specifications (w/o stats), with correct statistical specifications (w/ stats), and with intentionally 10\% biased specifications (w/ wrong stats). In the baseline condition (w/o stats), the model generates a reasonable dose distribution without explicit statistical guidance, relying on learned patterns from training data. The DVH curves show the dose to PTV and organs at risk follows general population-level patterns rather than personalized constraints. When provided with correct statistical specifications (w/ stats), the model adapts the dose distribution to match the specified constraints, visible in both the spatial dose maps and DVH curves. The PTV ring DVH shows controlled dose escalation that respects the specified mean and maximum dose limits. The brachial plexus receives minimal dose, maintaining the steep DVH gradient that indicates proper avoidance. Critically, the w/ wrong stats condition reveals that the model genuinely interprets and follows the language specifications rather than ignoring them. When provided with 10\% biased constraints, the dose distribution noticeably deviates from the reference, evidenced by altered DVH curves for multiple structures doses shift away from optimal values. The spatial dose map shows a visibly different dose gradient pattern compared to the correct specification case. The sensitivity to input specifications demonstrates that our proposed framework provides the controllability. 

\subsubsection{Justification of Uncertainty Utility}
We chose MC dropout because it provides the epistemic uncertainty through a single framework without additional network heads. The choice of M=3 forward passes balances uncertainty quality with inference speed. We validate uncertainty utility through ablation study of training Objectives and the rejection experiments. The ablation study indicates variance consistency learning improves dose prediction, indicating uncertainty regularization enhances generalization. Table~\ref{tab:R3} further examines whether the estimated uncertainty can identify less reliable predictions, which filters top 10\% and 20\% most uncertain predictions. With $M=3$, case-level uncertainty is the mean voxel-wise variance. Removing the 10\% and 20\% highest-uncertainty cases reduces MAE from 1.741 Gy to 1.677 Gy and 1.566 Gy, respectively. It suggests our variance estimation identify less reliable predictions, with high-variance regions correlating with challenging anatomical scenarios.

\section{Discussion}
The LGT framework addresses data heterogeneity in multi-institutional radiotherapy planning by leveraging semantic understanding rather than enforcing rigid terminology standardization. Clinical datasets often contain inconsistent structure names (e.g., synonymous labels for the same anatomy), which traditionally require manual mapping or ontology alignment. Instead, our method encodes natural language descriptions into semantically meaningful text embeddings and aligns them with imaging and dose features through contrastive learning in a shared embedding space. This strategy enables the model to treat synonymous or slightly varied annotations as semantically similar, preserving high mutual information across modalities while eliminating the need for predefined rules. The default decoder integrates the projected text embedding by spatial broadcasting and elementwise addition at the image bottleneck. This mechanism conditions dose reconstruction on the encoded planning specifications. \textcolor{revision}{In the mean time, a low-dose error in a radiosensitive OAR may remain consequential, motivating future structure-specific weighting or differentiable DVH constraints.} By transforming nomenclature variability into a source of semantic richness, the framework provides a flexible and clinically practical solution for heterogeneous radiotherapy data. \textcolor{revision}{Planning language specifications are generated from structured planning attributes using a controlled template. Therefore, LGT provides prompt-level semantic conditioning rather than general-purpose language reasoning. Robustness to arbitrary paraphrases, unseen terminology, and free-form clinician instructions remains to be evaluated.} \textcolor{revision}{The recurrence model uses imaging, anatomy, treatment specification, and dose-derived features. The binary endpoint records recurrence status at the last available follow-up; follow-up time and censoring are not modeled in this study.} 

The predicted dose is an anticipated distribution generated before physical plan optimization, not the final deliverable or delivered dose. Its potential uses include as 3D dose reference for objective selection, guidance for inverse planning, plan-quality comparison, and input to the retrospective recurrence model studied here. Translation into machine parameters, commissioned dose calculation, physics and physician review, and patient-specific quality assurance remain necessary before delivery. Generalization to additional or previously unseen anatomical sites remains future work. The LGT predicted dose can be used in workflows as (i) an 3D dose reference for setting objectives \cite{babier2022openkbp,gao2025generative,yu2025multicenter}, (ii) an initialization or guidance signal for downstream inverse planning \cite{gao2024multi,arberet2026ai}, (iii) plan quality assurance \cite{gronberg2023deepb}, and (iv) an input to the retrospective recurrence-risk model studied here.
The selected dose would guide, but not replace, machine-constrained inverse planning and commissioned dose calculation. Prospective evaluation, time-to-event modeling, additional generalization tests, and verification are required before clinical deployment.

\section{Conclusion}
In this work, we introduce Language-Guided Triplet Learning (LGT), a novel framework that advances radiotherapy planning through natural language conditioning for dose prediction and treatment outcome estimation\footnote{Disclaimers: The concepts and information presented in this paper are based on research results that are not commercially available. Future commercial availability cannot be guaranteed.}. By leveraging clinical language to encode treatment preferences and protocols, LGT transcends the limitations of site-specific models and enables flexible adaptation across diverse cancer sites and treatment modalities within a unified architecture. Our multimodal triplet contrastive learning strategy effectively aligns imaging features, dose distributions, and textual descriptions in a shared embedding space, capturing complex cross-modal relationships and enabling intuitive control through natural language. The joint learning framework integrates dose prediction with recurrent estimation, providing clinicians with both dose prediction and radiotherapy response estimation for potentially informed decision-making. We also collect RT-16K, a large-scale curated dataset encompassing 16,000+ radiotherapy cases across multiple anatomical sites, addressing the critical data scarcity challenge in this domain. Extensive experiments demonstrate LGT outperforms existing state-of-the-art methods while providing the flexibility to various clinical contexts through language conditioning.


\section*{Acknowledgment}
We thank all the contributors to the REQUITE project (https://requite.eu), including the patients, clinicians and nurses. The core REQUITE consortium consists of David Azria, Erik Briers, Jenny Chang-Claude, Alison M. Dunning, Rebecca M. Elliott, Vicki Emms, Corinne Faivre-Finn, Sara Gutierrez-Enriquez, Kerstie Johnson, Zoe Lingard, Tiziana Rancati, Tim Rattay, Barry S. Rosenstein, Dirk De Ruysscher, Petra Seibold, Elena Sperk, R. Paul Symonds, Hilary Stobart, Christopher Talbot, Ana Vega, Liv Veldeman, Tim Ward, Adam Webb and Catharine M.L. West. 

\bibliographystyle{IEEEtran}
\bibliography{refs}

\end{document}